\pdfoutput=1
\documentclass[letterpaper]{article} 
\usepackage{aaai2027} 
\usepackage[hyphens]{url} 
\usepackage{graphicx} 
\usepackage{natbib} 
\usepackage{caption} 
\usepackage{algorithm}
\usepackage{algorithmic}
\usepackage{booktabs}
\usepackage{amsmath,amssymb}
\usepackage{multirow}
\usepackage{placeins}
\usepackage{bm}
\newcommand{\odysse}{ODySE}

\title{\odysse: Evidence-Selected Minority-Aware Ranking for Pluralistic Preferences}
\author{
    Yujin Park\textsuperscript{\rm 1},
    Ikbeom Jang\textsuperscript{\rm 2}\thanks{Corresponding author.}
}
\affiliations{
    \textsuperscript{\rm 1}Hanyang University, Seoul, Republic of Korea\\
    \textsuperscript{\rm 2}Hankuk University of Foreign Studies, Yongin, Republic of Korea\\
    yujin1019a@hanyang.ac.kr, ijang@hufs.ac.kr
}
\begin{document}
\maketitle

\begin{abstract}
A single population ranking learned from pairwise judgments can be accurate on average while erasing coherent minority preferences; unrestricted per-rater models instead overfit sparse comparisons. We introduce \odysse{} (\emph{Orthogonal Dyadic Signal Estimation}), which learns regularized prototype-level residuals around a shared population anchor and selects more flexible reward representations using held-out evidence. Our aim is to recover underserved group orderings while retaining population-ranking fidelity. Across six image datasets and four controlled disagreement regimes, \odysse{} achieves the highest mean worst-group Kendall correlation ($.723$ versus $.602$ for HJA), with near-pooled global fidelity ($.747$ versus $.751$). In a 55-rater study, its fixed feature-conditioned reference reduces high-opposition cohort NLL (20\% of raters with the most training disagreements; $+.0174$) and worst-20\% rater NLL ($+.0085$) relative to Bayesian-CJ, with nominal 95\% bootstrap intervals excluding zero. The rater-macro NLL gain is smaller and inconclusive ($+.0053$); the rater-macro Brier score also improves. These results support recovery of heterogeneous rankings in controlled settings and targeted predictive gains in human judgments that a consensus ranking serves poorly, without establishing stable human preference groups.
\end{abstract}

\section{Introduction}

\begin{figure}[t]
\centering
\includegraphics[width=\columnwidth]{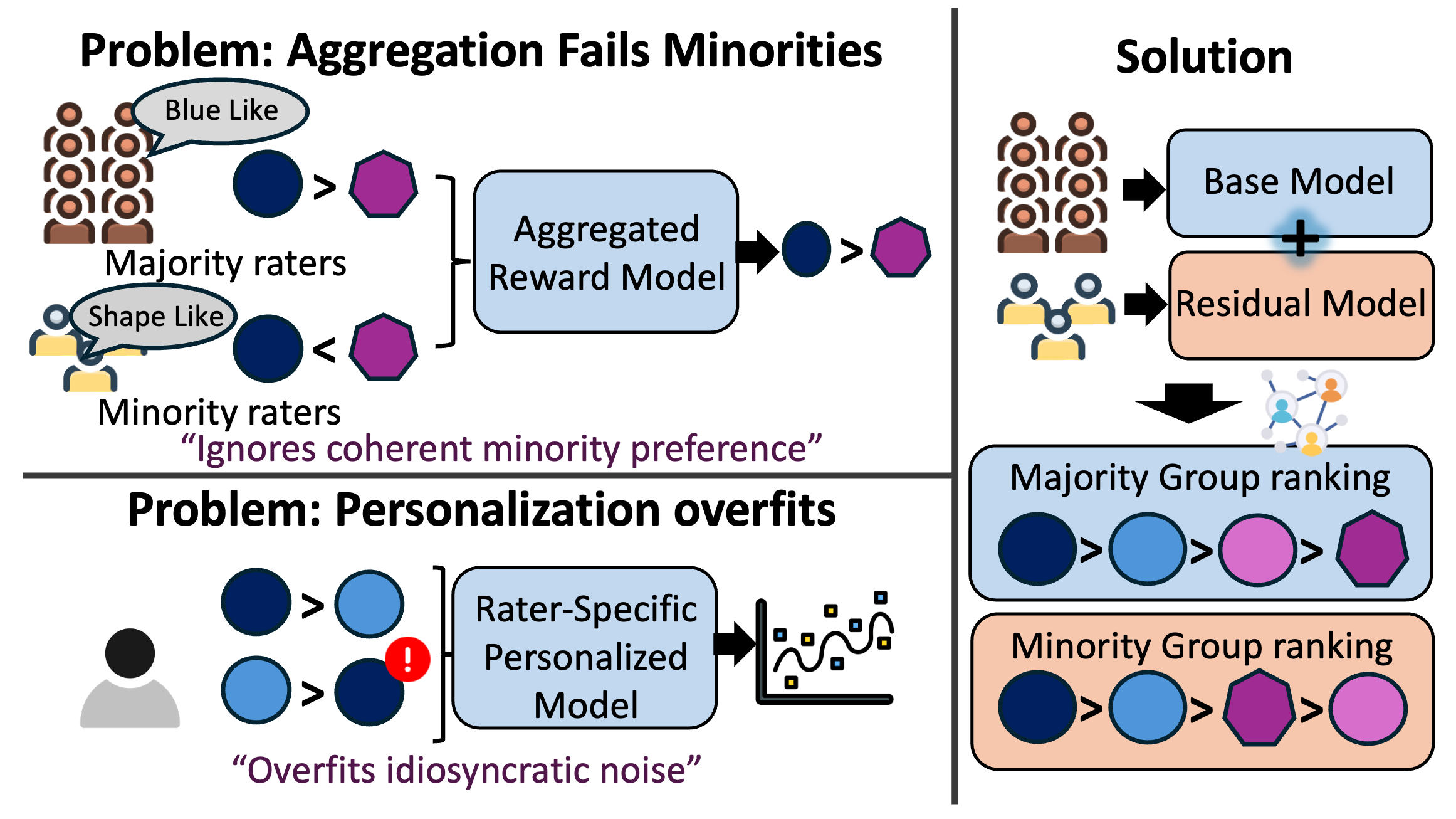}
\caption{\textbf{Motivation of ODySE.} Complete pooling suppresses a coherent shape-sensitive minority, whereas unrestricted per-rater personalization overfits sparse observations (left). ODySE combines a shared anchor with prototype-indexed group-level residuals to recover distinct majority and minority rankings (right).}
\label{fig:motivation}
\end{figure}

Reward models learned from pairwise human judgments typically collapse many raters into a single scalar reward and a single population ordering \citep{christiano2017deep,ouyang2022training}. This aggregation is sample-efficient and often appropriate when disagreements are primarily sampling noise. It becomes structurally inadequate, however, when a smaller but internally coherent group applies a different ranking criterion, such as prioritizing shape rather than color. In that case, a model can achieve high average agreement while repeatedly selecting outputs that the minority group disfavors \citep{sorensen2024roadmap,chakraborty2024maxmin}. For pluralistic alignment, the objective is to retain a useful population ranking while recovering group-specific orderings that an aggregate score can obscure. High global agreement alone does not establish such recovery.
A straightforward response is to personalize the reward model at the level of each rater. That approach exchanges the bias of pooling for a variance problem: each rater contributes only a sparse subset of comparisons, coverage is uneven, and a highly expressive model can fit idiosyncratic labels that do not generalize. The useful intermediate object is a \emph{recurring preference group}: raters whose directional departures from the population ranking are sufficiently similar to share statistical strength and sufficiently stable to transfer to held-out comparisons. Recovering such groups requires both expressive group-specific models and a mechanism that prevents unsupported flexible candidates from replacing a regularized reference. Figure~\ref{fig:motivation} summarizes this tension: complete pooling suppresses a coherent minority ordering, whereas unrestricted per-rater personalization can overfit sparse observations.

\odysse{} occupies the intermediate regime depicted in the figure by retaining a shared population anchor while learning prototype-indexed group residuals and admitting additional capacity only when supported by held-out evidence. Specifically, it begins from a shared population ranking, augments it with regularized group-level residuals indexed by training-discovered rater prototypes, and considers more flexible item-space or latent-group alternatives when the feature-conditioned reference is insufficient. Weakly supported group corrections are shrunk toward the population ranking, while additional representational capacity is introduced only when supported by out-of-sample prediction.
We evaluate two complementary aspects of this objective using image preferences. Controlled simulations with known groups measure worst-group ranking recovery alongside global fidelity. A repeated-measures human study tests whether the fixed feature-conditioned reference $M_{\mathrm{ref}}$ improves held-out predictions for raters underserved by consensus, alongside overall predictive performance.

Our contributions are fourfold:
First, we formulate pluralistic pairwise ranking around worst-group recovery and population fidelity as distinct, complementary evaluation objectives.
Second, we introduce \odysse{}, a regularized minority-aware ranking framework that combines group-level residuals indexed by learned prototypes with uncertainty-aware selection of more flexible reward representations.
Third, across ten baselines, four disagreement regimes, and six image datasets, \odysse{} improves mean worst-group Kendall correlation by $.121$ over HJA while retaining near-pooled population fidelity; targeted audits separate the roles of representation capacity and evidence gating.
Fourth, a 55-rater study evaluates $M_{\mathrm{ref}}$ on held-out judgments, finding larger predictive gains over Bayesian-CJ in the high-opposition cohort than across all raters; response-process diagnostics delimit this evidence.

\section{Related Work}

\paragraph{Consensus ranking and annotator reliability.}
Classical paired-comparison methods such as Bradley--Terry (BT) and HodgeRank estimate a shared ordering from pooled judgments \citep{bradley1952rank,jiang2011statistical}. We also compare against Bayesian-CJ, a Bayesian comparative-judgement baseline with uncertainty-guided pair selection \citep{pollitt2012method,gray5674499bayesian}. Crowd-BT models annotator reliability through label flipping \citep{chen2013pairwise}; our Dawid--Skene+BT baseline combines observer-error modeling \citep{dawid1979maximum} with a shared BT ranking. Judge-Aware BT introduces positive judge-specific discrimination parameters \citep{xu2026judgeaware}. These reliability-aware ranking baselines retain a shared latent item-score vector rather than estimating unrestricted group-specific score vectors. Reliability modeling can therefore absorb disagreement without representing it as a distinct preference ordering. This motivates separate evaluation of population-ranking fidelity and worst-group recovery.

\paragraph{Personalized and group-structured preference models.}
Mixed-effects and personalized approaches relax the single-ranking assumption in different ways. Parsimonious Mixed-Effects HodgeRank (MEH) combines a shared fixed effect with sparse annotator-specific deviations \citep{xu2016parsimonious,xu2019social}, whereas PAL shares preference structure across users to improve few-shot personalization \citep{chen2025pal}. Heterogeneous Judge-Aware ranking (HJA) explicitly decomposes consensus, judge sensitivity, and residual disagreement \citep{yu2026heterogeneous}; latent-class Bradley--Terry variants provide still more flexible group representations. These methods determine a particular form of heterogeneity in advance. ODySE instead compares shared, feature-conditioned, and flexible group representations using held-out predictive evidence, so that additional representational capacity is used only when supported by the observed comparisons.

\paragraph{Minority-aware alignment.}
Recent alignment methods emphasize that population-average reward can underserve smaller preference groups. MaxMin-RLHF optimizes the policy against the least rewarded learned preference component
\citep{chakraborty2024maxmin}, while SharedRep-RLHF improves sample efficiency by exploiting preference structure shared across groups \citep{mukherjee2026sharedrep}. Related theoretical work studies how user-type information affects the consistency and sample efficiency of direct alignment \citep{shirali2025direct}. These studies address policy alignment after specifying heterogeneous rewards or user types. ODySE addresses an earlier inference
question: which ranking representation is sufficiently supported by sparse pairwise evidence before group-specific optimization is trusted?

\paragraph{Distributional disagreement and human feedback.}
Persistent groups are not the only explanation for disagreement. Distributional Preference Learning models hidden contextual variation \citep{siththaranjan2024distributional}, while Pairwise Calibrated Rewards targets an identity-free distribution whose pairwise vote fractions match aggregate human preferences \citep{halpern2025pairwise}. Disagreement Deconvolution likewise distinguishes systematic disagreement from annotation noise \citep{gordon2021disagreement}. Task underspecification and response style can contribute to observed disagreement \citep{zhang2025diverging}, while tied preferences require explicit modeling \citep{liu2024ties,davidson1970ties}. We use these results to interpret the follow-up diagnostics in our human study; ODySE targets recurring directional preference structure rather than response-style modeling.

\section{Problem Formulation}

\subsection{Pairwise Feedback and Reward Structure}

Consider a set of $N$ items with pre-extracted, frozen representations $z_i\in\mathbb{R}^{d}$ and $A$ raters. Observation $k$ contains rater $a_k$, pair $(i_k,j_k)$, presentation-side indicator $p_k\in\{-1,+1\}$, and response $y_k\in\{+1,0,-1\}$ denoting $i_k\succ j_k$, Tie/Unsure, or $j_k\succ i_k$. A shared population reward $\theta\in\mathbb{R}^{N}$ induces a single global ordering. We use $c$ to index a preference prototype or reward component learned from training data. For residual-based candidates, the corresponding reward vector has the schematic form
\begin{equation}
\theta_c=\theta+Zv_c+r_c,
\label{eq:decomp}
\end{equation}
where $Zv_c$ is a feature-conditioned correction and $r_c$ is an optional item-space correction. For the item-space residual candidate, $r_c$ is constrained to be orthogonal to a candidate-specific feature anchor; this construction is used because the null space of the full $Z$ can be trivial when $d\ge N$. Equation~\eqref{eq:decomp} applies to the residual-based candidates rather than defining a single jointly fitted model; Cluster-BT and Mixture-BT-EM provide alternative heterogeneous representations. We reserve $g$ for the ground-truth latent groups used only in simulation evaluation.

The model-visible $Z$ is derived from frozen pretrained features, typically OpenCLIP ViT-B/32 \citep{radford2021learning,ilharco2021openclip}. These features constrain expressible preference departures; they are neither initial rewards nor learned from pairwise labels. The human model uses 16-dimensional CLIP-PCA; simulation preprocessing is specified in the supplement.

\subsection{Minority Recovery and Population Fidelity}

In simulation, ground-truth groups $g$ and their rewards $\theta_g^\star$ are fixed before labels are drawn and remain hidden during training. \odysse{} instead learns reward components indexed by $c$ without access to group labels; learned components are matched to ground-truth groups only for evaluation. The recovery target is a ranking for every latent group, including the smallest one, rather than a single ordering averaged over group sizes. In observational human data, group existence does not by itself reveal membership, nor does it indicate whether a response difference stems from image preference, Tie/Unsure propensity, or presentation behavior. We therefore distinguish a \emph{preference group}, which exhibits a reproducible item ordering, from an operational \emph{high-opposition cohort}, which is defined from training responses and evaluated on disjoint held-out pairs.

To evaluate latent-group recovery, learned components $c$ are matched to ground-truth groups $g$ at evaluation time; write $\pi(g)$ for the component matched to group $g$. For a shared-ranking estimator, the same ranking is compared with every ground-truth group.
We quantify recovery by the least accurately recovered ground-truth group:
\begin{equation}
\tau_{\mathrm{worst}}
=
\min_g
\tau\!\left(\widehat{\theta}_{\pi(g)},\theta_g^\star\right),
\label{eq:worst}
\end{equation}
where Kendall's $\tau$ measures rank agreement. Each ground-truth group can determine $\tau_{\mathrm{worst}}$ regardless of its size. To assess population fidelity, we also report
\begin{equation}
\tau_{\mathrm{global}}
=
\tau(\widehat{\theta}_{\mathrm{global}},\theta^\star)
\end{equation}
as a complementary measure, where $\widehat{\theta}_{\mathrm{global}}$ is the estimator's population-level output, distinct from its matched group-specific components. We seek high recovery and near-pooled fidelity jointly, not a hard non-degradation guarantee.

For the human analysis, let $s_{ij,-a}^{\mathrm{pop}}$ denote the Bayesian-CJ winner fitted on the training fold excluding focal rater $a$. We define a human rater's training-only opposition count as
\begin{equation}
C_a=\sum_{(a,i,j)\in D_{\mathrm{train}}^{\mathrm{dec}}}
\mathbf{1}\!\left[y_{aij}\ne s_{ij,-a}^{\mathrm{pop}}\right].
\label{eq:opposition}
\end{equation}
The top 20\% by $C_a$ in each split form the \emph{high-opposition cohort}; membership is training-defined and shared across models. High-opposition cohort NLL averages all held-out decisive-choice losses per selected rater and split, then averages the selected cells. Worst-20\% rater NLL averages the highest 20\% of rater-level mean NLLs across splits, selected separately for each model. Rater-macro NLL and rater-macro Brier score weight all raters equally. These measure targeted, tail-risk, and overall prediction, not ground-truth human ranking recovery.

We also audit \emph{consensus misses}: decisive held-out choices opposite a training-fold Bayesian-CJ consensus direction $s_k^{\mathrm{pop}}$. Let $\widehat s_k^{(M)}$ denote model $M$'s predicted winner. Set
\begin{equation}
m_k=\mathbf{1}[y_k\ne s_k^{\mathrm{pop}}],\qquad
\widehat m_k^{(M)}=\mathbf{1}[\widehat s_k^{(M)}\ne
s_k^{\mathrm{pop}}].
\label{eq:minority_event}
\end{equation}
The \emph{consensus-miss recall} of model $M$ is
\begin{equation}
R_{\mathrm{miss}}^{(M)}=
\frac{\sum_k m_k\widehat m_k^{(M)}}{\sum_k m_k}.
\label{eq:minority_recall}
\end{equation}
The sums range over the evaluation slice (the high-opposition cohort in Table~\ref{tab:human_recovery}). Consensus-miss recall is the fraction of misses correctly predicted; consensus-aligned retention is the corresponding specificity. Held-out accuracy measures the fraction of decisive choices correctly predicted. Recall is zero for the defining predictor itself, but not necessarily for a separately fitted or calibrated predictor. These are event-level metrics, not evidence of stable group membership.

\begin{algorithm}[t]
\caption{ODySE Training and Uncertainty-Aware Model Selection}
\label{alg:odyse}
\begin{algorithmic}[1]
\REQUIRE Comparisons $D$, item features $Z$, prototype count $K$,
candidate models $\mathcal{F}$

\STATE Split $D$ into training set $D_{\mathrm{train}}$ and validation set $D_{\mathrm{val}}$.
\STATE Fit the shared BT population model on $D_{\mathrm{train}}$.
\STATE Cluster training preference directions to discover $K$ prototypes.
\STATE Fit the regularized feature-conditioned reference model $M_{\mathrm{ref}}$.

\FOR{$f\in\mathcal{F}$}
    \STATE Fit candidate $f$ on $D_{\mathrm{train}}$.
    \STATE Compute validation NLL gains $\{\delta_{a,f}\}$ relative to $M_{\mathrm{ref}}$ using $D_{\mathrm{val}}$.
    \STATE Compute $\operatorname{LCB}_{.05}(\Delta_f)$ via rater bootstrap.
\ENDFOR

\STATE $\mathcal{E}\leftarrow \{f \in \mathcal{F} : \operatorname{LCB}_{.05}(\Delta_f)>0\}$

\IF{$\mathcal{E} \neq \varnothing$}
    \RETURN $\underset{f \in \mathcal{E}}{\operatorname{argmax}}\, \Delta_f$
\ELSE
    \RETURN $M_{\mathrm{ref}}$
\ENDIF
\end{algorithmic}
\end{algorithm}

\section{Method}

ODySE estimates prototype-specific image rankings around a shared population anchor. It estimates candidate reward representations and increases their capacity only when the added heterogeneous structure demonstrates verifiable transfer to held-out comparisons.

\subsection{Prototype-Specific Reward Candidates}

ODySE first fits a feature-conditioned residual reference model. For a training-discovered prototype $c$ and pair $(i,j)$, its reward-score difference is defined as
\begin{equation}
d^{\mathrm{ref}}_{cij}
=
(\theta_i-\theta_j)
+(z_i-z_j)^\top v_c,
\label{eq:score}
\end{equation}
where $\theta$ is the shared reward and $v_c$ is a regularized prototype-specific feature coefficient. Let $t_{aij}=(y_{aij}+1)/2$ and
$\ell_{\mathrm{BT}}(t,d)=-t\log\sigma(d)-(1-t)\log[1-\sigma(d)]$.
After prototype assignment, ODySE first refits and centers the shared BT anchor, holding it fixed in the residual fit, where $d^{\mathrm{ref}}_{cij}(v)$ denotes Equation~\eqref{eq:score} with $\theta=\widehat\theta$ and $v_c=v$:
\begin{align}
\widehat\theta
&=\arg\min_{\mathbf 1^\top\theta=0}\Big\{
\sum_n w_n\ell_{\mathrm{BT}}
\!\left(t_n,\theta_{i_n}-\theta_{j_n}\right)\nonumber\\
&\qquad+\frac{\lambda_\theta}{2}\lVert\theta\rVert_2^2\Big\},\nonumber\\
\widehat v_c(\lambda_c)
&=\arg\min_v\Big\{
\sum_{n:c(a_n)=c}w_n\ell_{\mathrm{BT}}
\!\left(t_n,d^{\mathrm{ref}}_{c i_n j_n}(v)\right)\nonumber\\
&\qquad+\frac{\lambda_c}{2}\lVert v\rVert_2^2\Big\}.
\label{eq:feature_objective}
\end{align}
We employ sequential conditional refitting for $\theta$ and $v_c$. A zero-centered Gaussian prior $v_c\sim\mathcal{N}(0,\lambda_c^{-1}I)$ regularizes the residual coefficients, with $\lambda_c$ estimated via a Laplace-evidence fixed point. This adaptive shrinkage drives weakly supported corrections toward zero, allowing sparse raters to borrow statistical strength from the population. Observation weights $w_n$ can incorporate training-only reliability diagnostics. To initialize groups, an auxiliary BT fit estimates regularized rater directions $u_a$ through $u_a^\top(z_i-z_j)$. Euclidean $k$-means clusters the raw $\ell_2$-regularized $u_a$ vectors without unit normalization or nuisance coefficients. Known raters retain their training nearest-centroid assignments during held-out scoring. 

Equation~\eqref{eq:score} defines the pairwise score of the reference model $M_{\mathrm{ref}}$, which serves as the default against which all flexible candidates $f\in\mathcal{F}$ are evaluated on the audit data. The orthogonal candidate fits latent item-space corrections and refits prototype scores (Supplement S2.2); Cluster-BT and Mixture-BT-EM use separate parameterizations.

\paragraph{Candidate reward representations.}
ODySE uses a shared anchor and compares the regularized feature-conditioned reference $M_{\mathrm{ref}}$ with three flexible candidates: the orthogonal item-space residual, Cluster-BT, and Mixture-BT-EM.
Cluster-BT also appears as a directly fitted comparator in Table~\ref{tab:simulation} and the human study; within ODySE, however, it is a gated candidate and is used only when supported by held-out evidence.
The flexible candidates provide greater capacity for preference structure that is poorly represented by the frozen feature space, but are correspondingly more susceptible to overfitting under sparse or contaminated comparison graphs.

\subsection{Evidence-Gated Candidate Selection}

Let $M_{\mathrm{ref}}$ denote the fitted feature-conditioned reference model and let $\mathcal{F}$ denote the set of flexible candidate reward representations. For each $f\in\mathcal{F}$ and each rater with reserved audit comparisons, let $\delta_{a,f}$ be the mean negative log-likelihood (NLL) under $M_{\mathrm{ref}}$ minus that under $f$. The rater-macro validation gain is
\[
\Delta_f=|\mathcal A_{\mathrm{audit}}|^{-1}\sum_{a\in\mathcal A_{\mathrm{audit}}}\delta_{a,f},
\]
where $\mathcal A_{\mathrm{audit}}$ is the set of raters with audit comparisons and positive values favor candidate $f$.

To limit selection of unsupported complexity, we resample raters and compute a one-sided lower confidence bound (LCB) for each candidate gain. Canonical \odysse{} considers candidate $f$ eligible only when
\begin{equation}
\operatorname{LCB}_{.05}(\Delta_f)>0.
\label{eq:gate}
\end{equation}
ODySE selects one eligible family per split for all raters and prototypes, maximizing $\Delta_f$; otherwise it returns $M_{\mathrm{ref}}$. The macro audit gain selects supported capacity, not the worst-group evaluation target; this gate guarantees neither group-wise non-degradation nor simultaneous confidence coverage.

For the item-space residual candidate, the orthogonality condition acts as a structural regularizer that prevents redundant parameterization across the feature and item spaces. Cluster-BT and Mixture-BT-EM do not use this constraint. Greater expressivity is admitted only when it improves prediction on held-out comparisons rather than merely fitting finite-sample variation.

\begin{table*}[t]
\centering
\footnotesize
\renewcommand{\arraystretch}{1.05}
\setlength{\tabcolsep}{2pt}

\caption{\textbf{Worst-group ranking recovery and global fidelity across six image datasets.}
Each regime reports mean$\pm$SD Kendall $\tau$ across six dataset-level means after
averaging ten seeds within each dataset. Across-regime columns first average
the four regimes within each dataset. Bold and underline denote the best and
second-best displayed means, not statistical significance. Higher is better.}
\label{tab:simulation}

\begin{tabular*}{\textwidth}{@{}ll@{\extracolsep{\fill}}cccccc@{}}
\toprule
& & \multicolumn{5}{c}{\textbf{Worst-group Recovery ($\bm{\tau_{\mathrm{worst}}}$)}} & \\
\cmidrule(lr){3-7} 

\textbf{Type} & \textbf{Method} &
\shortstack[c]{\textbf{Mean}\\\bm{$\tau_{\mathrm{worst}}$}} & 
\shortstack[c]{\textbf{Feature-}\\\textbf{visible}} &
\shortstack[c]{\textbf{Minority +}\\\textbf{contamination}} &
\shortstack[c]{\textbf{Sparse}\\\textbf{coverage}} &
\shortstack[c]{\textbf{Feature-}\\\textbf{orthogonal}} &
\shortstack[c]{\textbf{Global}\\\bm{$\tau_{\mathrm{global}}$}} \\
\midrule

\multirow{3}{*}{\shortstack[l]{Shared-\\ranking}}
& Pooled BT
& $.254\!\pm\!.013$ & $.253\!\pm\!.016$ & $.245\!\pm\!.013$
& $.252\!\pm\!.013$ & $.264\!\pm\!.013$ & \underline{$.751\!\pm\!.016$}\\
& Bayesian-CJ
& $.253\!\pm\!.013$ & $.253\!\pm\!.016$ & $.245\!\pm\!.012$
& $.252\!\pm\!.012$ & $.264\!\pm\!.013$ & \underline{$.751\!\pm\!.016$}\\
& HodgeRank
& $.254\!\pm\!.013$ & $.253\!\pm\!.016$ & $.245\!\pm\!.013$
& $.252\!\pm\!.013$ & $.264\!\pm\!.013$ & \underline{$.751\!\pm\!.016$}\\
\midrule

\multirow{3}{*}{\shortstack[l]{Reliability-\\aware}}
& Crowd-BT
& $.176\!\pm\!.028$ & $.162\!\pm\!.038$ & $.166\!\pm\!.045$
& $.181\!\pm\!.030$ & $.196\!\pm\!.021$ & $.714\!\pm\!.028$\\
& Dawid--Skene+BT
& $.083\!\pm\!.048$ & $.063\!\pm\!.063$ & $.074\!\pm\!.063$
& $.121\!\pm\!.051$ & $.074\!\pm\!.033$ & $.578\!\pm\!.043$\\
& JA-BT
& $-.037\!\pm\!.022$ & $-.032\!\pm\!.028$ & $-.035\!\pm\!.029$
& $-.044\!\pm\!.025$ & $-.035\!\pm\!.014$ & $.408\!\pm\!.021$\\
\midrule

\multirow{5}{*}{\shortstack[l]{Heterogeneity-\\aware}}
& Parsimonious MEH
& $.267\!\pm\!.012$ & $.265\!\pm\!.016$ & $.252\!\pm\!.012$
& $.276\!\pm\!.011$ & $.277\!\pm\!.013$ & \underline{$.751\!\pm\!.016$}\\
& Cluster-BT
& $.528\!\pm\!.043$ & $.563\!\pm\!.070$ & $.394\!\pm\!.068$
& $.548\!\pm\!.072$ & $.605\!\pm\!.045$ & $\bm{.752\!\pm\!.014}$\\
& Mixture-BT
& $.513\!\pm\!.047$ & $.551\!\pm\!.076$ & $.364\!\pm\!.077$
& $.539\!\pm\!.075$ & $.599\!\pm\!.048$ & $.726\!\pm\!.012$\\
& HJA
& \underline{$.602\!\pm\!.008$} & \underline{$.600\!\pm\!.006$} & \underline{$.572\!\pm\!.008$}
& \underline{$.627\!\pm\!.017$} & \underline{$.608\!\pm\!.005$} & $.651\!\pm\!.034$\\
& \textbf{\odysse{} (ours)}
& $\bm{.723\!\pm\!.021}$ & $\bm{.813\!\pm\!.023}$ & $\bm{.647\!\pm\!.032}$
& $\bm{.798\!\pm\!.021}$ & $\bm{.631\!\pm\!.050}$ & $.747\!\pm\!.014$\\
\bottomrule
\end{tabular*}
\end{table*}

\section{Experimental Setup}

\subsection{Simulation Study}

\paragraph{Datasets and representations.}
We use six image datasets (PARA, KonIQ-10k, LIVE Challenge, FIQS, DeepDRiD, and LDCT-IQAC) that supply distinct item distributions \citep{gong2025fiqs,liu2022deepdrid,yang2022para,hosu2020koniq,ghadiyaram2016massive,lee2023ldct,lee2025ldct}. Each provides a 16-dimensional base geometry and a frozen rich bank (typically 512-dimensional OpenCLIP ViT-B/32 \citep{radford2021learning,ilharco2021openclip}), reduced by PCA to 64 components and residualized against the base geometry as detailed in the supplement. 

\paragraph{Simulation environment and disagreement regimes.}
Each simulated environment contains 300 items, 200 raters, and 150 comparisons per rater. We generate four genuine preference groups in proportions 10/30/30/30\%; the smallest group is not necessarily the worst-performing group in Table~\ref{tab:simulation}. Independent 60/20/20 rater and edge partitions supply the first two partitions for fitting, the last edge partition of fitted raters for gating, and the last rater partition for exclusion. Recovery uses hidden rankings. As detailed in Table~\ref{tab:simulation}, we evaluate four distinct regimes across ten random seeds: (i) \emph{feature-visible disagreement}, (ii) \emph{minority with contamination} (30 contaminants and 170 genuine raters with group counts 17/51/51/51), (iii) \emph{sparse coverage} (restricting each rater to 35\% of items), and (iv) \emph{feature-orthogonal disagreement} (group directions generated outside the feature-based construction).

\paragraph{Optimization and implementation details.}
ODySE and its shared baselines use L-BFGS-B with analytic gradients and the iteration limits and stopping criteria specified in the supplement. In simulation, observation weights are uniform ($w_n=1$); in the human deployment, $w_n$ incorporates a training-fold behavioral consensus-agreement signal. To initialize groups, training-fold preference directions are clustered via $k$-means into $K=4$ prototypes (ablated over $K \in \{1,2,8\}$). A prototype requires at least $\max(5, d/2)$ supporting comparisons to retain a non-zero residual. Flexible candidates are strictly selected via bootstrap-derived lower confidence bounds. Full hyperparameters are provided in the supplementary material.

\paragraph{Baselines and inference.}
To contextualize \odysse{}'s performance, Table~\ref{tab:simulation} categorizes evaluated baselines into three types: \emph{Shared-ranking} (pooled BT, Bayesian-CJ, global HodgeRank), \emph{Reliability-aware} (Crowd-BT, Dawid--Skene+BT, JA-BT), and \emph{Heterogeneity-aware} (parsimonious MEH, Cluster-BT, Mixture-BT, HJA). In our implementation, Cluster-BT clusters training-fold standardized, smoothed rater net-win vectors and fits a separate BT item-score vector within each cluster, whereas Mixture-BT-EM estimates component-specific BT scores and soft rater assignments by expectation--maximization. Both use training data only; initialization, regularization, and stopping criteria are detailed in the supplementary material. Cluster-BT is a directly fitted cluster-specific BT comparator, whereas its use inside \odysse{} is subject to the evidence gate in Section~4.2. We report mean$\pm$SD Kendall $\tau$ across the six dataset-level means for both worst-group ($\tau_{\mathrm{worst}}$) and global ($\tau_{\mathrm{global}}$) recovery. Confidence intervals use paired hierarchical bootstrapping (resampling datasets, then paired seeds).

\subsection{Human Preference Study}

\paragraph{Participants and procedure.}
We recruited 60 human raters via Prolific. Quality filtering yielded a final cohort of 55 human raters who completed three within-subject sessions over 120 PARA images (9,900 responses, including 828 Tie/Unsure). Disagreement with the population was never an exclusion criterion. The inferential unit is the human rater, supporting rater-level paired inference on within-human-rater contrasts rather than treating the 9,900 labels as independent observations.

\paragraph{Estimators, splits, and evaluation.}
The two live comparators were selected to represent distinct structural and acquisition assumptions while remaining compatible with real-time refitting in the deployed system. Bayesian-CJ is an active shared-ranking method, whereas Cluster-BT is a passive heterogeneity-aware method that estimates cluster-specific rankings. HJA was retained for the offline controlled benchmark but not used as a live acquisition arm because our implementation used a non-convex PyTorch/SGD training loop that did not satisfy this refitting constraint. Human raters were therefore counterbalanced across Bayesian-CJ, Cluster-BT, and \odysse{} using a Latin-square design. Events from all acquisition arms are pooled before fold assignment, ensuring that all estimators are evaluated on the same held-out judgments across eight repeated 80/20 splits.
Table~\ref{tab:human} evaluates fixed $M_{\mathrm{ref}}$, not the full selector. Each split uses outer-training responses for fitting, routing, and matched calibration; assignments and calibration are fixed for held-out scoring.

We report high-opposition cohort NLL, worst-20\% rater NLL, rater-macro NLL, and rater-macro Brier score (NLL and Brier score are proper scoring rules; \citealp{gneiting2007strictly}). Rater-macro NLL was designated the primary endpoint in the submission; the revised order reflects the recovery objective, not a new pre-specified hierarchy. Cohort membership follows Equation~\eqref{eq:opposition}; sensitivity analyses use the opposition rate $C_a/n_a^{\mathrm{dec}}$ and a beta-binomial shrunken rate. We also report descriptive consensus-miss recall, held-out accuracy, and, in the supplement, F1 and consensus-aligned retention.

\section{Results}
\subsection{Simulation Results}

\paragraph{Worst-group recovery with population fidelity.}
Table~\ref{tab:simulation} evaluates whether group-specific rankings can be recovered without substantially sacrificing population fidelity. \odysse{} achieves the highest mean $\tau_{\mathrm{worst}}$ in all four regimes. Its paired gains over HJA have 95\% confidence intervals excluding zero in the feature-visible ($+.213$, 95\% CI $[.194,.234]$), contamination ($+.075$, $[.048,.104]$), and sparse-coverage ($+.171$, $[.148,.202]$) regimes. In the feature-orthogonal regime, \odysse{} again achieves the highest point estimate ($.631$ versus $.608$ for HJA), although the paired difference is inconclusive ($+.023$, 95\% CI $[-.033,.069]$).
Across regimes, \odysse{} improves mean worst-group correlation over HJA by $+.121$ (95\% CI $[.100,.139]$). Its global correlation remains close to pooled BT ($.747$ versus $.751$; a point-estimate gap of $.004$). The reliability-aware baselines, by contrast, fail to recover the reversed group orderings, showing that reliability reweighting alone cannot substitute for heterogeneous reward representation.

\paragraph{Candidate coverage versus selection rule.}
The supplementary selector audit holds candidate fits fixed to isolate the selection rule. Canonical \odysse{} reaches an overall worst-group mean of $.723$, about $.006$ below the oracle value of $.728$. Relative to validation-only selection ($.721$), the bootstrap LCB improves recovery primarily under contamination and sparse coverage. An optional subgroup-level consistency constraint is more conservative but yields no empirical gain and reduces feature-orthogonal recovery to $.617$, so it is excluded from canonical \odysse{}. In a separate targeted three-seed component audit, the complete configuration achieves $.517$; removing either feature residuals or training-only prototype discovery reduces worst-group recovery to $.253$, whereas removing robust clipping or auxiliary guards changes the mean by at most $.001$. Full audits are detailed in the supplementary material.

\subsection{Human Study Results}

\begin{table}[t]
\centering
\setlength{\tabcolsep}{2pt}

\caption{\textbf{Human study: Targeted and overall preference prediction.}
The high-opposition cohort selects the 20\% of raters with the most decisive training choices opposing focal-rater-excluded Bayesian-CJ. Worst-20\% rater NLL averages the highest-loss raters separately for each model. Rater-macro scores weight raters equally. $M_{\mathrm{ref}}$ is the fixed ODySE reference. Gain is the loss reduction relative to Bayesian-CJ; brackets show nominal 95\% rater-bootstrap CIs.} 
\label{tab:human}

\begin{tabular}{@{} l c c c c @{}}
\toprule
\textbf{Metric} 
& \begin{tabular}[c]{@{}c@{}}\textbf{Bayesian-}\\\textbf{CJ}\end{tabular} 
& \begin{tabular}[c]{@{}c@{}}\textbf{Cluster-}\\\textbf{BT}\end{tabular} 
& \textbf{$M_{\mathrm{ref}}$}
& \begin{tabular}[c]{@{}c@{}}\textbf{Gain} \\ $[\mathrm{CI}]$\end{tabular} \\
\midrule

\begin{tabular}[c]{@{}l@{}}High-opposition \\ cohort NLL $\downarrow$\end{tabular} 
& .600 & .585 & \textbf{.582} 
& \begin{tabular}[c]{@{}c@{}}$+.017$ \\ $[.005, .034]$\end{tabular} \\
\addlinespace[0.4em]

\begin{tabular}[c]{@{}l@{}}Worst-20\% \\ rater NLL $\downarrow$\end{tabular} 
& .652 & .659 & \textbf{.643} 
& \begin{tabular}[c]{@{}c@{}}$+.009$ \\ $[.001, .018]$\end{tabular} \\
\midrule
\begin{tabular}[c]{@{}l@{}}Rater-macro \\ NLL $\downarrow$\end{tabular} 
& .543 & .544 & \textbf{.537} 
& \begin{tabular}[c]{@{}c@{}}$+.005$ \\ $[-.001, .012]$\end{tabular} \\
\addlinespace[0.4em]

\begin{tabular}[c]{@{}l@{}}Rater-macro \\ Brier score $\downarrow$\end{tabular} 
& .183 & .181 & \textbf{.180} 
& \begin{tabular}[c]{@{}c@{}}$+.003$ \\ $[.001, .006]$\end{tabular} \\

\bottomrule
\end{tabular}
\end{table}

\begin{table}[t]
\centering
\small
\renewcommand{\arraystretch}{1.2}
\setlength{\tabcolsep}{4pt}

\caption{\textbf{Human study: Consensus-miss recovery and held-out accuracy.}
Within the high-opposition cohort, a consensus miss is a held-out decisive choice opposite the training-fold Bayesian-CJ direction. Consensus-miss recall is the fraction of such choices correctly predicted. Held-out accuracy is the fraction of decisive choices correctly predicted. Brackets show nominal 95\% rater-bootstrap CIs.}
\label{tab:human_recovery}

\begin{tabular}{@{} l c c c @{}}
\toprule
\textbf{Metric}
& \textbf{Bayesian-CJ}
& \textbf{Cluster-BT}
& \textbf{ODySE} \\
\midrule

Consensus-miss
& \multirow{2}{*}{.000}
& .082 
& \textbf{.165} \\
recall $\uparrow$ 
& 
& \scriptsize{[.058, .108]} 
& \scriptsize{\textbf{[.128, .213]}} \\
\addlinespace[0.4em]

Held-out accuracy $\uparrow$
& .719
& .732
& \textbf{.736} \\

\bottomrule
\end{tabular}
\end{table}

\begin{table}[t]
\centering
\setlength{\tabcolsep}{2.5pt}

\caption{\textbf{Human study: Disentangling human-rater response habits from group preferences.} 
NLL comparison of the reported ODySE human estimator against consensus (Shared BT) and personalized (Human-rater-specific BT) baselines on the PARA cohort. Gain is the reference minus alternative NLL; brackets denote 95\% human-rater-bootstrap CIs.}
\label{tab:human_decomp}

\begin{tabular}{@{} l l c c @{}}
\toprule
\textbf{Target} & 
\textbf{Model} & 
\textbf{NLL} $\downarrow$ & 
\textbf{Gain} $[\mathrm{CI}]$ \\
\midrule

\multirow{2}{*}{\shortstack[l]{Tie/Unsure \\ propensity}} 
& Ref: Pop.\ Tie rate & .288 & $+.050$ \\
& Alt: Rater Tie rates & .238 & $[.034, .069]$ \\
\addlinespace[0.4em]

\multirow{2}{*}{\shortstack[l]{Decisive choice \\ (vs.\ Consensus)}} 
& Ref: Shared BT & .545 & $+.007$ \\
& Alt: ODySE & .537 & $[.002, .013]$ \\
\addlinespace[0.4em]

\multirow{2}{*}{\shortstack[l]{Decisive choice \\ (vs.\ Individual)}} 
& Ref: Rater-spec.\ BT & .550 & $+.013$ \\
& Alt: ODySE & .537 & $[-.006, .030]$ \\

\bottomrule
\end{tabular}
\end{table}

\paragraph{Prediction for underserved raters.}
Table~\ref{tab:human} shows that the fixed reference reduces high-opposition cohort NLL from $.600$ to $.582$ (gain $+.0174$, nominal 95\% CI $[.0047,.0343]$) and worst-20\% rater NLL from $.652$ to $.643$ (gain $+.0085$, $[.0007,.0175]$), relative to Bayesian-CJ. Cohort NLL gains persist under opposition-rate and beta-binomial definitions ($+.012$ $[.001,.027]$ and $+.015$ $[.004,.031]$). Comparisons with Cluster-BT remain inconclusive across cohort definitions. These results support targeted prediction and lower tail risk, not stable group identification.

\paragraph{Overall prediction and localization.}
The reference attains the lowest point estimates of rater-macro NLL and rater-macro Brier score. Relative to Bayesian-CJ, rater-macro NLL improves by $+.0053$ (95\% CI $[-.0010,.0121]$), an inconclusive contrast; rater-macro Brier score improves by $+.003$ ($[.001,.006]$). The post-hoc accounting $0.8(.0023)+0.2(.0174)\approx .0053$ illustrates why the aggregate gain is modest despite larger improvements within the high-opposition cohort. This localization, rather than uniform superiority, is the relevant human counterpart to the controlled recovery results.

\paragraph{Consensus-miss recovery.}
Table~\ref{tab:human_recovery} reports consensus-miss recall within the high-opposition cohort of $.165$ for ODySE versus $.082$ for Cluster-BT, with similar reported held-out accuracy ($.736$ versus $.732$). Recall is threshold-dependent; its trade-off with consensus-aligned retention matters. The supplement reports nonzero all-event Bayesian-CJ recall, which a slice change alone cannot explain if its predictor equals the defining direction. These estimates remain descriptive pending verification of the prediction conventions and accuracy scope.

\paragraph{Post-hoc response diagnostic.}
Table~\ref{tab:human_decomp} shows that rater-specific Tie/Unsure modeling reduces held-out Tie NLL from $.288$ to $.238$ (gain $+.050$, 95\% CI $[.034,.069]$), whereas the reported ODySE estimator reduces decisive-choice NLL over a response-matched shared ranking by $.007$ ($[.002,.013]$). These are different targets, not an effect-size ratio. A controlled position-term ablation yields a worst-group change of $-.003$ ($[-.010,.003]$), providing no clear evidence of an effect.

\FloatBarrier

\section{Discussion}

\paragraph{Minority-group recovery and selection mechanism.}
When coherent group-specific rankings exist, a single population model can preserve strong population-level fidelity while systematically erasing minority structure. \odysse{} addresses this tension in the controlled settings by combining prototype-level partial pooling with evidence-gated access to more expressive representations. The worst-group and global correlations show that group recovery need not come at the expense of a substantially degraded population ordering.
The component and selector audits distinguish representational capacity from the selection rule. Prototype discovery and residual representations supply the capacity needed to recover heterogeneous rankings: removing either component reduces worst-group correlation from $.517$ to $.253$ in the targeted component audit. The evidence gate then determines when that capacity is warranted. With candidate fits held fixed, canonical \odysse{} reaches $.723$, about $.006$ below the oracle value of $.728$, and improves over validation-only selection under contamination and sparse coverage. Thus, representation coverage provides the recoverable signal, while evidence gating makes that capacity deployable without making flexible models the default.

\paragraph{Human evidence and the localization of minority-aware gains.}
The fixed reference reduces high-opposition cohort NLL and worst-20\% rater NLL over Bayesian-CJ. The former targets the same underserved raters within each split; the latter measures each model's loss tail. Rater-macro scores assess overall prediction, with an inconclusive NLL difference. This is complementary predictive evidence, not direct human worst-group ranking recovery or proof of stable group identity.

\paragraph{Alignment relevance.}
Although our controlled and observational experiments operate in the image domain, the underlying inference problem maps naturally to pluralistic alignment settings such as RLHF: items correspond to candidate textual outputs, and $Z$ to frozen embedding representations. ODySE addresses an upstream alignment question---whether minority-conditioned rewards are sufficiently supported by sparse pairwise feedback \textit{before} they are used for downstream policy optimization. The image domain provides controlled ground truth for a focused validation of this inference mechanism.

\paragraph{Limitations.}
The controlled results depend on the frozen feature representation $Z$. The shared item scores and item-space alternatives are also transductive: although the prototype-specific increment $z^\top v_c$ extends to unseen items, end-to-end unseen-item scoring requires an inductive parameterization of the shared anchor. Finally, the 55-rater, 120-image human study evaluates the fixed reference on held-out pairs of known raters, not the full selector or zero-shot rater generalization. The high-opposition cohorts are training-defined stress tests rather than validated latent groups.

\paragraph{Future Directions.}
Our diagnostics show that rater-specific response habits can masquerade as preference heterogeneity: modeling Tie/Unsure propensity at the rater level yields a large held-out improvement, whereas the position-term ablation yields no detectable contribution to worst-group recovery. Future group-aware models should therefore separate nuisance response processes---including Tie propensity, choice stochasticity, presentation position, and attention---from directional preference structure. Extending this separation to large-scale language-model feedback is a direct next step.

\section{Conclusion}

A useful pluralistic ranking should preserve population-level fidelity without erasing recoverable minority orderings. \odysse{} combines a shared population anchor, regularized prototype-level corrections, and evidence-selected representations. In controlled settings, it achieves the strongest mean worst-group recovery among the evaluated baselines while retaining near-pooled global fidelity. In human judgments, the fixed reference reduces high-opposition cohort NLL and worst-20\% rater NLL over consensus, with a smaller, inconclusive rater-macro NLL gain. Together, these findings support minority-sensitive partial pooling as a means of representing heterogeneous preferences, while distinguishing controlled ranking recovery from targeted human prediction.

\bibliography{references}
\end{document}


\maketitle

\section{Supplementary Overview}
\label{sec:supp-overview}

This supplement provides the technical and empirical details supporting
the main paper. Section~\ref{sec:supp-method} gives the complete
\odysse{} specification and evidence-gated data flow.
Section~\ref{sec:supp-controlled} details the controlled
data-generating processes, per-dataset results, component and selector
ablations, candidate activation, and prototype-count sensitivity.
Section~\ref{sec:supp-human} documents the human-study interface,
quality control, acquisition procedure, model fitting and calibration,
proper-score analysis, cohort sensitivity, and response-process
diagnostics. Optimization and model-selection settings are reported
with the corresponding methods, and
Section~\ref{sec:supp-reproducibility} summarizes the common randomization
and resampling procedures.

All model fitting and selection use training or audit data only; the controlled family gate uses reserved audit edges, and the human outer held-out observations are reserved for final evaluation. Method names
and evaluation procedures follow those of the main paper throughout.

\section{Full ODySE Specification}
\label{sec:supp-method}

\subsection{Prototype Discovery and Feature-Conditioned Reference}

All item representations are extracted before pairwise-model fitting and remain frozen.

\paragraph{Prototype-discovery model.}
Before fitting any prototype-specific reward candidate, \odysse{} estimates training-fold rater
directions with a preparatory pairwise model. This model is used only to produce the clustering
coordinates $u_a$; it is neither reported as a baseline nor considered by the evidence gate. For
observation $n=(a,i,j)$, let $x_{ij}=z_i-z_j$, $t_n\in[0,1]$, and
$p_n\in\{-1,+1\}$. The prototype-discovery logit is
\begin{equation}
\eta_n=\exp(\xi_a)\!\left[(\theta_i-\theta_j)+u_a^\top x_{ij}+b_a\right]+\rho_a p_n,
\label{eq:supp-aux}
\end{equation}
with objective
\begin{align}
\mathcal L_{\mathrm{aux}}
={}&\sum_n w_n\ell_{\mathrm{BT}}(t_n,\eta_n)
+\frac{\lambda_\theta}{2}\lVert\theta\rVert_2^2 \\
&+\frac{\lambda_{\mathrm{ann}}}{2}
\sum_a\!\left(\lVert u_a\rVert_2^2+\xi_a^2+b_a^2+\rho_a^2\right).
\label{eq:supp-aux-objective}
\end{align}
Here $\ell_{\mathrm{BT}}(t,d)=-t\log\sigma(d)-(1-t)\log[1-\sigma(d)]$. Decisive labels use $t_n\in\{0,1\}$; Tie/Unsure labels, when included in this fit, use the soft target $t_n=.5$. Only the raw $\ell_2$-regularized $u_a$ vectors enter Euclidean $k$-means, without unit normalization; ground-truth simulation groups are never used for prototype discovery.

\paragraph{Prototype-discovery settings.}
We set $\lambda_\theta=\lambda_{\mathrm{ann}}=1$ and optimize
Equation~\eqref{eq:supp-aux-objective} with L-BFGS-B for at most 120 iterations.
Prototype discovery uses $K_{\mathrm{proto}}=4$, $k$-means++ initialization, 10 restarts,
and random seed 0. The fitted intercept, inverse-temperature, and position coefficients are not
clustering coordinates.

After prototype assignment, the reference model performs the shared-BT and prototype-residual fits in main Equations~(7)--(8). The centered shared estimate $\widehat\theta$ is held fixed while solving for each $v_c$. With $s_{ck}$ denoting the nonnegative eigenvalues of the unregularized residual-loss Hessian, the empirical-Bayes precision update is
\begin{align}
\gamma_c &= \sum_k\frac{s_{ck}}{s_{ck}+\lambda_c},\\
\lambda_c &\leftarrow
\operatorname{clip}\!\left(
\frac{\gamma_c}{\lVert\widehat v_c(\lambda_c)\rVert_2^2+10^{-8}},
10^{-3},10^4\right).
\label{eq:supp-eb}
\end{align}
\paragraph{Reference-model settings.}
The shared-BT anchor uses an $\ell_2$ penalty of 1. Each conditional feature-residual problem is
optimized with L-BFGS-B for at most 200 iterations. Starting from $\lambda_c=2$, the
conditional solve/update cycle runs for at most eight steps, clips the precision to
$[10^{-3},10^4]$, and stops when the absolute change in log precision is below $10^{-2}$.
A prototype with fewer than $\max(5,d/2)$ supporting comparisons retains a zero residual and
falls back to the shared ranking.

\subsection{Orthogonal Item-Space Candidate}
\label{sec:supp-orthogonal}

The implementation distinguishes a 16-dimensional base geometry
$H\in\mathbb{R}^{N\times16}$ from the frozen rich feature bank. The 512-dimensional OpenCLIP
bank reported in the main paper is the stored source representation for most pools; DeepDRiD
uses its concatenated pretrained blocks. Within each selected 300-item pool, the source bank is
centered and reduced by full-SVD PCA to 64 components without using pairwise labels. The
64-dimensional cap was fixed in the confirmatory configuration for every pool, DGP, and seed and
was not selected using validation or test outcomes. Denote this model-visible matrix by
$Z_{64}$. Let $B=[\mathbf 1,H]$ and $P_B=B(B^\top B)^{\dagger}B^\top$. We residualize it against
the base geometry,
\begin{equation}
\widetilde Z=(I-P_B)Z_{64},
\label{eq:supp-residualize}
\end{equation}
standardize its columns, and define the candidate-specific anchor
\begin{equation}
Q_{\perp}=\operatorname{orth}([\mathbf 1,\widetilde Z])
\label{eq:supp-anchor}
\end{equation}
using a thin QR decomposition after dropping numerically singular columns. The item-space basis $V$ satisfies
\begin{equation}
\mathbf 1^\top V=0,
\qquad
Q_{\perp}^\top V=0.
\label{eq:supp-orth-constraints}
\end{equation}
Its realizable rank is bounded by
\begin{equation}
r_{\max}=\max\!\left(0,\min\{N-\operatorname{rank}(Q_{\perp}),A_{\mathrm{fit}}-1\}\right).
\end{equation}

For rater $a$, the latent item-space contribution is $r_a=Vq_a$. Writing $v_i^\top$ for row $i$ of $V$, the pairwise score is
\begin{equation}
d_n=\exp(\xi_a)\!\left[(\theta_i-\theta_j)+x_{ij}^\top u_a+(v_i-v_j)^\top q_a\right].
\end{equation}
The fitted objective is
\begin{align}
\mathcal L_{\perp}
={}&\sum_n\ell_{\mathrm{BT}}(t_n,d_n)
+\frac{\lambda_\theta}{2}\lVert\theta\rVert_2^2
+\frac{\lambda_V}{2}\lVert V\rVert_F^2 \\
&+\frac{\lambda_{\mathrm{coord}}}{2}
\sum_a\!\left(\lVert u_a\rVert_2^2+\lVert q_a\rVert_2^2\right)
+\frac{\lambda_{\log\beta}}{2}\sum_a\xi_a^2.
\label{eq:supp-orth-objective}
\end{align}
Projection enforces the constraints on $V$ after each item update. For simulation evaluation, the standardized $q_a$ vectors are clustered and a shrinkage-regularized Bradley--Terry score is refit within each discovered prototype. The resulting prototype score is therefore a refitted component ranking, not a literal centroid $Vq_c$.

\paragraph{Candidate search and optimization.}
The orthogonal candidate considers latent ranks $r\in\{0,1,2,3,4\}$ and internal component
counts $K_{\perp}\in\{1,2,3,4,6\}$. This internal count is distinct from the reference
prototype count $K_{\mathrm{proto}}$. Each fit uses three alternating item/rater updates, with
L-BFGS-B iteration caps of 120 and 80 for the item and rater blocks, respectively. The penalties
are $\lambda_\theta=1$, $\lambda_{\mathrm{coord}}=2$,
$\lambda_{\log\beta}=2$, and $\lambda_V=.25$.

\subsection{Flexible Candidates and Evidence Gate}

Cluster-BT clusters standardized, smoothed rater net-win vectors and fits a ridge-penalized BT score within each cluster. Mixture-BT-EM estimates component-specific BT scores and soft rater responsibilities through the rater-level mixture likelihood
\begin{align}
\mathcal L_{\mathrm{mix}}
={}&\sum_a\log\!\left[
\sum_c\pi_c
\prod_{n:a_n=a}
\sigma(d_{nc})^{t_n}
\sigma(-d_{nc})^{1-t_n}
\right] \\
&+(\alpha_\pi-1)\sum_c\log\pi_c,
\end{align}
where $d_{nc}=\theta_{c,i_n}-\theta_{c,j_n}$. Each M-step solves a responsibility-weighted ridge-BT problem. As standalone baselines, both models are fitted directly on training data. Inside \odysse{}, they are flexible candidates evaluated against the feature-conditioned reference.

\paragraph{Candidate-specific settings.}
Cluster-BT uses standardized smoothed net-win vectors and selects
$K_{\mathrm{CBT}}\in\{2,\ldots,6\}$ by silhouette score, with $k$-means++ initialization
and 20 restarts. Its standard ridge penalty is $10^{-3}$; clusters with fewer than 100 labels use
penalty 5 and pseudo-count shrinkage 200 toward the population score. Mixture-BT-EM is initialized
from Cluster-BT, uses $\alpha_\pi=1.1$ and ridge penalty $10^{-3}$, runs for at most 50 EM
iterations with relative tolerance $10^{-5}$, and discards components with fitted mixing weight
below $.05$.

For the outer audit, routing is defined only for raters in $R_{01}$ who have reserved $E_2$
comparisons. Cluster-BT reuses each rater's hard cluster label learned from $E_{01}$, whereas
Mixture-BT-EM reuses that rater's $E_{01}$ posterior responsibility vector and routes by its
maximum-responsibility component. The $E_2$ responses do not update either assignment. Raters in
$R_2$ are neither routed nor scored by the family gate, so this experiment makes no zero-shot
routing claim for previously unseen raters.

The controlled study creates independent stratified rater partitions $R_0/R_1/R_2$ and within-rater edge partitions $E_0/E_1/E_2$, each in proportions 60/20/20. Table~\ref{tab:data-flow} records their use. The outer evidence gate evaluates the orthogonal, Cluster-BT, and Mixture-BT-EM candidates against $M_{\mathrm{ref}}$ on $E_2$. It uses 300 rater-bootstrap draws and takes the fifth percentile of the rater-macro NLL gain as a one-sided lower confidence bound. A flexible candidate is eligible only when this bound is positive. Among eligible candidates, \odysse{} selects the one with the largest mean gain for all raters and prototypes in the split; if none is eligible, it returns $M_{\mathrm{ref}}$. The candidate-wise macro gain does not imply group-wise non-degradation or simultaneous confidence coverage.

\begin{table*}[t]
\centering
\small
\setlength{\tabcolsep}{4.6pt}
\caption{Use of rater and edge partitions in the controlled study. $R_{01}=R_0\cup R_1$ and $E_{01}=E_0\cup E_1$. Model fitting and selection use observed comparisons only; ground-truth groups and rankings are accessed only for final Kendall-$\tau$ evaluation.}
\label{tab:data-flow}
\begin{tabular}{@{}llll@{}}
\toprule
Stage & Raters & Edges & Purpose / output \\
\midrule
Feature reference & $R_{01}$ & $E_{01}$ & Prototype discovery, shared score, and feature residuals \\
Direct flexible fits & $R_{01}$ & $E_{01}$ & Cluster-BT and Mixture-BT-EM parameters and memberships \\
Orthogonal internal selection & $R_{01}$ & $E_0/E_1$ & Fit ranks on $E_0$ and validate each rank on $E_1$ \\
Orthogonal refit & $R_{01}$ & $E_{01}$ & Refit the internally selected rank before family comparison \\
Outer family audit & $R_{01}$ & $E_2$ & Per-rater NLL gain and bootstrap LCB; no parameter updates \\
Ranking evaluation & -- & -- & Kendall $\tau$ against hidden population and group scores \\
Reserved raters & $R_2$ & all & Excluded from fitting, internal selection, and family gating \\
\bottomrule
\end{tabular}
\end{table*}

\section{Controlled Study Construction and Results}
\label{sec:supp-controlled}

\subsection{Data-Generating Regimes and Inference}

The six item pools provide distinct fixed geometries rather than naturally occurring value groups: PARA, KonIQ-10k, LIVE Challenge, FIQS, DeepDRiD, and LDCT-IQAC \citep{yang2022para,hosu2020koniq,ghadiyaram2016massive,gong2025fiqs,liu2022deepdrid,lee2023ldct,lee2025ldct}. Frozen OpenCLIP features provide the rich image representation for most pools \citep{radford2021learning,ilharco2021openclip}.

Each environment contains 300 items, 200 raters, and 150 comparisons per rater. The four latent-group proportions are 10\%, 30\%, 30\%, and 30\%; 20\% of each rater's comparison budget uses common anchor pairs. The canonical group-deviation scale is 1.6, and all ten-seed results use seeds 100--109. The four regimes are:
\begin{enumerate}
\item \textbf{Feature-visible disagreement}: group reward deviations are generated from the residualized rich bank and therefore lie in the span available to the feature-conditioned reference.
\item \textbf{Minority with contamination}: the total remains 200 raters. Thirty raters
  (15\%) are assigned contaminant label $-1$ rather than a genuine preference-group label; the
  remaining 170 raters are allocated to the four genuine groups in the normalized
  10/30/30/30\% proportions, giving counts 17/51/51/51. The contaminant labels follow random,
  side-biased, or noisy shared-ranking response processes. Thus contamination does not add
  raters or make the proportions exceed 100\%, and worst-group recovery is computed over the
  four genuine groups only.
\item \textbf{Sparse coverage}: each rater is restricted to a random 35\% subset of items while retaining the comparison budget.
\item \textbf{Feature-orthogonal disagreement}: group-specific item-space directions are generated outside the feature-based construction. Unlike the feature-visible regime, the planted deviations are not generated from the feature-conditioned coordinates.
\end{enumerate}

For a genuine rater $a$ in group $g(a)$, define
\begin{equation}
\theta_{ai}=\theta_i^0+\delta_{g(a),i}
+\mathbb{1}\{D=\text{Sparse}\}\,\kappa r_{ai},\qquad \kappa=.60,
\end{equation}
where $r_a$ is a standardized rater-specific direction in the residualized rich-feature span
(present only in the sparse regime). With independently drawn
$\beta_a\sim\operatorname{LogNormal}(0,.25^2)$, every selected pair is labeled by
\begin{equation}
y_{aij}\sim\operatorname{Bernoulli}\!\left(
\sigma\!\left[\beta_a(\theta_{ai}-\theta_{aj})\right]\right).
\label{eq:supp-label-dgp}
\end{equation}
The pair graph, common-anchor draw, display side, and 60/20/20 edge split are generated before
labels; display side does not enter Equation~\eqref{eq:supp-label-dgp} for genuine raters.

The 30 contaminants are assigned cyclically by their post-genuine index, producing exactly ten
raters of each subtype. For a sampled uniform $U\sim\operatorname{Unif}(0,1)$, the three rules
are: fair random, $y=\mathbb{1}[U<.5]$; fixed-side response,
$y=\mathbb{1}[U<.9]$ under one display orientation and
$y=\mathbb{1}[U<.1]$ under the reverse orientation; and noisy shared ranking, where
$y^{0}\sim\operatorname{Bernoulli}(\sigma(\theta_i^0-\theta_j^0))$ is independently flipped
with probability $.35$. Contaminant inverse temperatures and genuine group scores are not used
by these three rules.

Ranking recovery is measured by evaluation-matched worst-group Kendall $\tau$ alongside population Kendall $\tau$ as a complementary fidelity measure. Paired hierarchical confidence intervals resample datasets and then paired seeds within dataset.

\subsection{Per-Dataset Recovery}

\begin{table*}[t]
\centering
\small
\setlength{\tabcolsep}{4.0pt}
\caption{Per-pool recovery for the baselines and the ODySE variant with LCB plus subgroup consistency (see Table~\ref{tab:selector-variants}), not the canonical selector in main Table~1. Each cell reports population-fidelity Kendall $\tau_{\mathrm{global}}$ / worst-group Kendall $\tau_{\mathrm{worst}}$, averaged over four regimes and ten seeds; higher is better. Bold marks the highest displayed worst-group value in each row.}
\label{tab:per-dataset}
\begin{tabular}{@{}lccccc@{}}
\toprule
Dataset & Pooled BT & Cluster-BT & Mixture-BT-EM & HJA & \shortstack{\textbf{ODySE}\\(LCB + consistency)} \\
\midrule
DeepDRiD & .758/.249 & .760/.540 & .728/.527 & .652/.602 & .755/\textbf{.705} \\
FIQS & .745/.248 & .747/.484 & .725/.465 & .633/.586 & .742/\textbf{.721} \\
KonIQ-10k & .742/.246 & .744/.492 & .722/.475 & .637/.603 & .741/\textbf{.677} \\
LDCT-IQAC & .777/.265 & .776/.594 & .746/.586 & .717/.608 & .771/\textbf{.740} \\
LIVE Challenge & .749/.273 & .751/.499 & .726/.485 & .640/.605 & .746/\textbf{.734} \\
PARA & .732/.239 & .735/.556 & .709/.541 & .624/.607 & .729/\textbf{.736} \\
\bottomrule
\end{tabular}
\end{table*}

Among the displayed methods, the LCB-plus-subgroup-consistency variant has the highest worst-group mean on all six pools while retaining a global score close to the pooled and Cluster-BT baselines. Its per-pool mean is approximately $.719$, not the canonical $.723$; the canonical per-pool scores are not supplied by this table. For readability, the table
omits the remaining shared, reliability-aware, and MEH baselines, whose aggregate
$\tau_{\mathrm{worst}}$ values in main Table~1 are at most $.267$; main Table~1 remains the
complete 11-method comparison.

\subsection{Component Ablation}

The component audit uses the same six item pools and four regimes but only seeds 100--102; it is separate from the ten-seed family-selection benchmark. Table~\ref{tab:component-ablation} reports the aggregate worst-group endpoint because the population score is unchanged across these variants.

\begin{table}[t]
\centering
\small
\setlength{\tabcolsep}{3.5pt}
\caption{Structured-reference ablation on six pools, four regimes, and paired seeds 100--102. Entries report worst-group Kendall $\tau_{\mathrm{worst}}$ (mean$\pm$SD across six pool-level means; higher is better). $\Delta$ is relative to the complete reference.}
\label{tab:component-ablation}
\begin{tabular}{@{}lcc@{}}
\toprule
Variant & $\tau_{\mathrm{worst}}$ & $\Delta\tau_{\mathrm{worst}}$ \\
\midrule
Complete structured reference & $.517\!\pm\!.047$ & -- \\
Without feature residual & $.253\!\pm\!.012$ & $-.264$ \\
Without prototype discovery & $.253\!\pm\!.012$ & $-.264$ \\
Without robust clipping & $.516\!\pm\!.048$ & $-.001$ \\
Without subspace/ranking safeguards & $.517\!\pm\!.047$ & $.000$ \\
\bottomrule
\end{tabular}
\end{table}

\begin{table}[t]
\centering
\small
\setlength{\tabcolsep}{1.8pt}
\caption{Representations activated by the canonical bootstrap-LCB gate. Percentages are over 60 worlds per regime and sum to 100\% within each row. Ref. denotes the feature-conditioned reference and Ortho. the orthogonal item-space candidate.}
\label{tab:selection-frequency}
\begin{tabular}{@{} l r r r r @{}}
\toprule
Regime & Ref. & Ortho. & Cluster-BT & \shortstack[r]{Mixture-\\BT-EM} \\
\midrule
Feature-visible          & 100.0 &   0.0 & 0.0 & 0.0 \\
Minority + contamination & 100.0 &   0.0 & 0.0 & 0.0 \\
Sparse coverage          & 100.0 &   0.0 & 0.0 & 0.0 \\
Feature-orthogonal       &   0.0 &  28.3 & 36.7 & 35.0 \\
\midrule
Across regimes           &  75.0 &   7.1 & 9.2 & 8.8 \\
\bottomrule
\end{tabular}
\end{table}

Feature residuals and training-only prototype discovery are load-bearing in this audit: removing either returns recovery to the pooled-ranking floor. Robust clipping and the subspace/ranking safeguards are not strongly exercised by these worlds.

\subsection{Selector Variants and Candidate Activation}

Table~\ref{tab:selector-variants} holds candidate fits fixed and changes only the rule that maps audit performance to a selected representation. Table~\ref{tab:selection-frequency} reports which candidate the canonical bootstrap-LCB rule selects.

\begin{table*}[t]
\centering
\small
\renewcommand{\arraystretch}{1.04}
\setlength{\tabcolsep}{3.8pt}
\caption{Effect of the selection rule with candidate fits held fixed across 240 controlled worlds. Regime and ``Overall worst'' columns report worst-group Kendall $\tau$; ``Overall global'' reports population Kendall $\tau$. The oracle uses hidden rankings and is not deployable.}
\label{tab:selector-variants}
\begin{tabular}{@{}lcccccc@{}}
\toprule
Selection rule & \shortstack{Feature-\\visible} & \shortstack{Minority +\\contamination} & \shortstack{Sparse\\coverage} & \shortstack{Feature-\\orthogonal} & Overall worst & Overall global \\
\midrule
Feature reference only & .813 & .647 & .798 & .263 & .631 & .751 \\
Validation NLL only & .813 & .641 & .797 & .631 & .721 & .747 \\
Bootstrap LCB (canonical) & .813 & .647 & .798 & .631 & .7225 & .747 \\
LCB + subgroup consistency & .813 & .647 & .798 & .617 & .719 & .747 \\
Oracle family selector & .813 & .655 & .798 & .647 & .728 & .749 \\
\bottomrule
\end{tabular}
\end{table*}

The feature reference alone cannot recover the feature-orthogonal structure. Access to the flexible family raises the overall worst-group mean from $.631$ to $.721$ under validation-only selection. The bootstrap LCB recovers the canonical $.7225$ result and remains within $.0059$ of the oracle before rounding. It returns the feature reference in every feature-visible, contaminated, and sparse world, while selecting one of the flexible candidates in every feature-orthogonal world.

\subsection{Prototype-Count Sensitivity}
\label{sec:supp-k-sensitivity}

Because the controlled worlds contain four ground-truth groups, $K\in\{1,2\}$ cannot represent every ordering. Both $K=4$ and $K=8$ recover feature-visible and sparse structures; neither recovers feature-orthogonal disagreement without the outer flexible family. Canonical $K=4$ was fixed before this sensitivity analysis. Removing the prototype-discovery position term changes the across-regime mean by $-.0032$ (95\% CI $[-.0096,.0032]$), providing no evidence that this term drives the controlled gain.

\section{Human Study Procedure and Supporting Analyses}
\label{sec:supp-human}

\subsection{Interface, Quality Control, and Acquisition}

\begin{figure*}[t]
    \centering
    \includegraphics[width=0.9\textwidth]{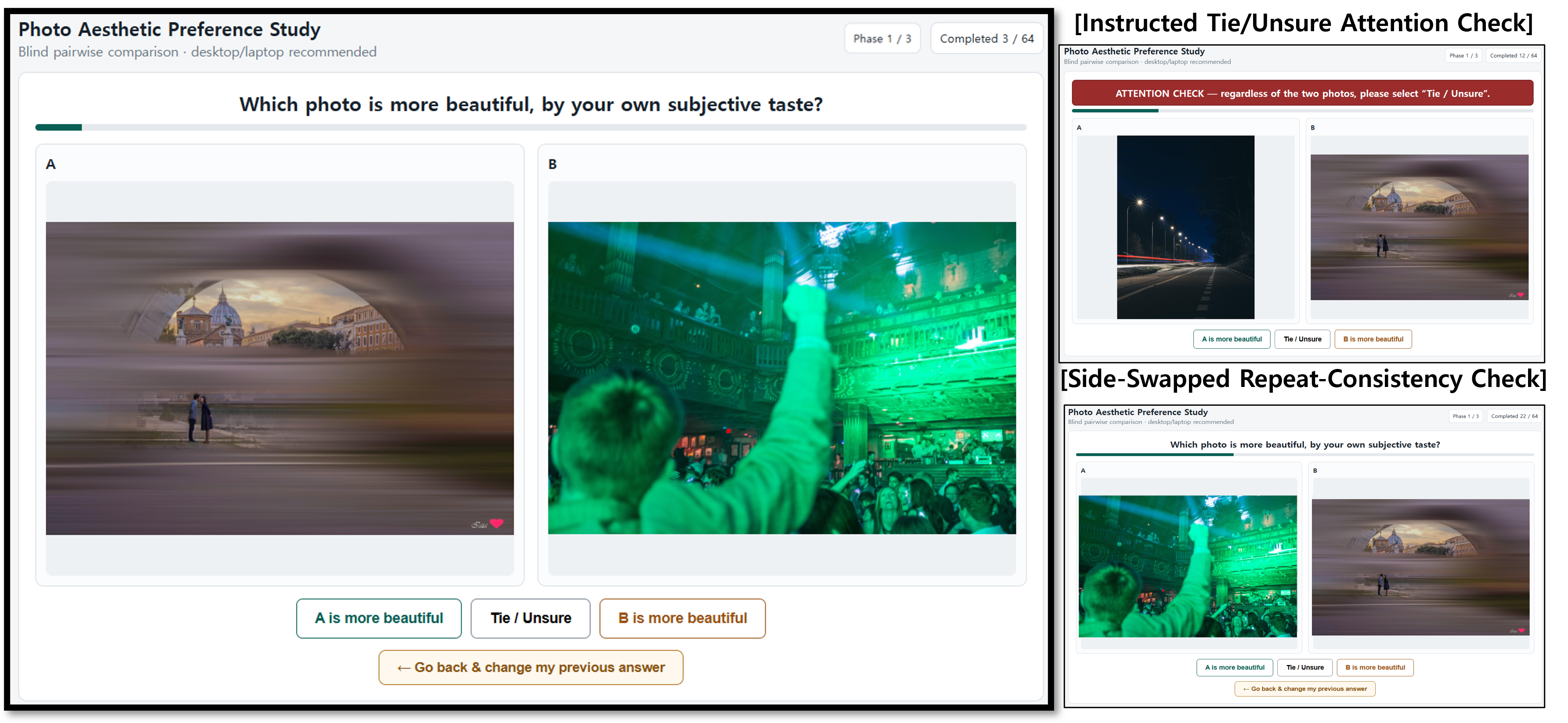}
    \caption{\textbf{Human-study interface and quality-control trials.}
    \emph{Left:} scored pairwise comparison with three response options.
    \emph{Top right:} instructed Tie/Unsure attention check.
    \emph{Bottom right:} side-swapped repeat used to assess consistency
    after reversing image position. Practice and QC trials were excluded
    from model fitting and evaluation.}
    \label{fig:supp-human-interface}
\end{figure*}

The blind interface displayed two PARA images at matched size and asked
which was more beautiful according to the participant's own subjective
taste. Responses were \emph{A is more beautiful}, \emph{Tie/Unsure},
and \emph{B is more beautiful}; the left, down, and right arrow keys
provided equivalent shortcuts. Display side was randomized for each
research pair, and participants could revise the immediately preceding
non-QC response. A walkthrough, two practice comparisons, and an
identical-image practice check preceded the scored study; practice
responses were not analyzed. Figure~\ref{fig:supp-human-interface}
shows the scored interface and the two in-session quality-control trial
types.

\begin{table}[t]
\centering
\small
\setlength{\tabcolsep}{1.8pt}
\caption{Effect of prototype count $K$ on the feature-conditioned reference across 240 worlds. Columns report worst-group Kendall $\tau$; FV, MC, SC, and FO denote the four disagreement regimes. $K=4$ is canonical, bold numeric values are column maxima, and population $\tau$ is $.751$ for every $K$.}
\label{tab:k-sensitivity}
\begin{tabular}{@{}crrrrr@{}}
\toprule
$K$ & FV & MC & SC & FO & Mean worst \\
\midrule
1 & .253 & .245 & .252 & .264 & .254 \\
2 & .258 & .248 & .259 & .264 & .257 \\
\textbf{4} & \textbf{.813} & .647 & \textbf{.798} & .263 & .631 \\
8 & .800 & \textbf{.773} & .786 & \textbf{.266} & \textbf{.656} \\
\bottomrule
\end{tabular}
\end{table}

We recruited 60 unique Prolific participants. Analytic inclusion
required completion of all three sessions, passing every instructed
attention check, and side-swapped repeat consistency of at least $.70$.
The instructed trial displayed an explicit banner requiring
\emph{Tie/Unsure} independently of the two images. Side-swapped repeats
re-presented an earlier research pair with its left and right positions
exchanged; consistency was scored by image identity rather than screen
side.

Five participants failed the pre-specified participant-level rule:
four missed at least one instructed check, and one passed the instructed
checks but fell below the repeat-consistency threshold. Disagreement
with the population ranking, the frequency of Tie/Unsure responses, and
minority-like preference patterns were never exclusion criteria. The
remaining 55 participants each completed three sessions of 60 scored
comparisons, yielding 9,900 responses over 120 images, including 828
Tie/Unsure responses. Each session contained three side-swapped repeats
and one instructed Tie/Unsure check. QC and practice trials were
excluded from model fitting and evaluation. Included participants
received US\$7.13.

The cyclic Latin-square orders were Bayesian-CJ--ODySE--Cluster-BT ($n=16$), ODySE--Cluster-BT--Bayesian-CJ ($n=21$), and Cluster-BT--Bayesian-CJ--ODySE ($n=18$). Bayesian-CJ selected population-uncertain pairs, Cluster-BT used passive pair assignment, and ODySE used disagreement- and prototype-aware assignment. Models were refit after every 25 new scored responses within an arm; QC responses did not trigger refitting.

\paragraph{Human-study reference-model fitting.}
The human loss comparison in main Table~2 evaluates fixed $M_{\mathrm{ref}}$, not the full evidence-gated selector used in the controlled study. Prototype discovery and fitting use only the outer training portion, and the outer held-out fold is reserved for final scoring.

More precisely, in each outer split a training-only prototype-discovery multi-annotator BT model is fitted
to the pooled responses from all three acquisition arms using the frozen 16-dimensional CLIP-PCA
features. Tie/Unsure responses enter this discovery fit with soft target $.5$. The fitted
participant directions $u_a$ alone are clustered into $K=4$ prototypes by $k$-means (10
restarts, seed 0). The feature-conditioned reference then fits a reliability-weighted shared BT
score $\widehat\theta$ and, holding it fixed, one empirical-Bayes feature residual
$\widehat v_c$ per prototype. For participant $a$ routed to training-discovered prototype
$c(a)$, its pairwise score is
\begin{equation}
d^{\mathrm{ref}}_{aij}
=(\widehat\theta_i-\widehat\theta_j)
+(z_i-z_j)^\top\widehat v_{c(a)}.
\label{eq:supp-human-reference}
\end{equation}
This fixed reference is the human estimator for main Table~2. Known participants retain their training nearest-centroid assignments during held-out scoring. Neither held-out responses nor acquisition-arm identity determines $c(a)$. The flexible-family gate is not part of the reported loss comparison.

\paragraph{Training-only response calibration.}
After model fitting, each of the three estimators receives the same training-only calibration procedure. Calibration uses decisive outer-training responses only and is fitted separately for Bayesian-CJ, Cluster-BT, and fixed $M_{\mathrm{ref}}$ under an identical objective and penalty. First, a model-specific global slope
$\beta_0^{(M)}$ minimizes Bernoulli NLL for
$\sigma(\beta_0^{(M)}d^{(M)}_{aij})$. Participant $a$ then receives
$(\beta_a^{(M)},\rho_a^{(M)})$ minimizing
\begin{multline}
\frac{1}{n_a}\sum_{n:a_n=a}
\ell_{\mathrm{BT}}\!\left(t_n,
\beta_a^{(M)}d_n^{(M)}+\rho_a^{(M)}p_n\right) \\
+\frac{3}{n_a}\!\left[
(\beta_a^{(M)}-\beta_0^{(M)})^2+(\rho_a^{(M)})^2\right].
\label{eq:supp-human-calibration}
\end{multline}
Both stages use Nelder--Mead. Participants with fewer than eight decisive training responses use
$(\beta_0^{(M)},0)$. Held-out probabilities are
$\sigma(\beta_a^{(M)}d^{(M)}_{aij}+\rho_a^{(M)}p_{aij})$. Thus ``matched'' means that every
estimator receives the same training-only calibration procedure and penalty, not that numerical
calibration coefficients are shared across estimators.

\subsection{Targeted and Overall Preference Prediction}
\label{sec:supp-human-proper}

The human loss comparison (main Table~2) evaluates fixed $M_{\mathrm{ref}}$ and uses eight repeated 80/20 splits, keeping every rater--canonical-pair unit within one fold. In each split, the \emph{high-opposition cohort} comprises the eleven raters (20\%) with the most decisive training responses opposite the focal-rater-excluded Bayesian-CJ consensus direction. Held-out outcomes never determine membership. NLL and Brier score are proper scoring rules \citep{gneiting2007strictly}.

\paragraph{Metric definitions.}
\emph{High-opposition cohort NLL} averages the held-out rater--split NLL cells for the 11 training-selected raters per split, weighting each selected cell equally. The cohort is shared across models; all decisive held-out choices of its members are evaluated, not only consensus misses. \emph{Worst-20\% rater NLL} averages the 11 largest rater-level eight-split mean NLLs, selected separately for each model. \emph{Rater-macro NLL} averages decisive held-out event losses within each rater and split, then across splits and raters. \emph{Rater-macro Brier score} uses the corresponding rater-macro aggregation of Brier scores. These metrics distinguish targeted prediction, tail risk, and overall prediction; none measures ground-truth human group rankings.

The exact NLL triplets (high-opposition cohort / worst-20\% rater / rater-macro) are $.5995/.6515/.5427$ for Bayesian-CJ, $.5847/.6585/.5439$ for Cluster-BT, and $.5821/.6430/.5373$ for $M_{\mathrm{ref}}$. Relative to Bayesian-CJ, high-opposition cohort NLL and worst-20\% rater NLL gains are $+.0174$ $[.0047,.0343]$ and $+.0085$ $[.0007,.0175]$; rater-macro NLL and rater-macro Brier score gains are $+.0053$ $[-.0010,.0121]$ and $+.0030$ $[.0007,.0055]$. The rater-macro NLL contrast remains inconclusive. The revised order follows the recovery objective without changing the original inferential status (see main Section~5.2).

Human confidence intervals are nominal; the reported intervals use 5,000 paired participant-bootstrap replicates with random seed
20260820 and percentile endpoints at $.025$ and $.975$. A replicate samples the 55 participant
identities with replacement and keeps each sampled participant's paired predictions from all
methods and all eight splits together. Rater-macro contrasts recompute the mean paired gain; worst-20\% rater NLL recomputes each model's highest-loss 20\% within the bootstrap sample before differencing. For high-opposition cohort NLL, all split-specific selected cells belonging to a sampled participant are retained together, preserving repeated-split dependence.

\begin{table}[t]
\centering
\small
\setlength{\tabcolsep}{1.2pt}
\caption{Sensitivity of high-opposition cohort NLL to the training-only opposition score. B-CJ and C-BT denote Bayesian-CJ and Cluster-BT; overlap is mean Jaccard similarity with the opposition-count cohort. Gain is B-CJ NLL minus fixed $M_{\mathrm{ref}}$ NLL. Lower NLL is better; bold marks the row minimum.}
\label{tab:cohort-sensitivity}
\begin{tabular}{@{}lrrrrr@{}}
\toprule
Score & B-CJ & C-BT & $M_{\mathrm{ref}}$ & Overlap & Gain [95\% CI] \\
\midrule
Count & .5995 & .5847 & \textbf{.5821} & 1.000 & +.0174 [.0047,.0343] \\
Rate & .5925 & \textbf{.5784} & .5803 & .697 & +.0122 [.0010,.0272] \\
Beta-binomial & .5906 & \textbf{.5738} & .5754 & .730 & +.0152 [.0039,.0310] \\
\bottomrule
\end{tabular}
\end{table}

The high-opposition cohort NLL gain of $M_{\mathrm{ref}}$ over Bayesian-CJ remains positive under all three definitions. The point-estimate ordering of $M_{\mathrm{ref}}$ and Cluster-BT changes under rate-based selection, so the human evidence supports improvement over consensus without establishing uniform superiority over the heterogeneity-aware comparator.

\paragraph{Threshold-dependent operating points.}
The separately reported all-event diagnostic gives ODySE consensus-miss recall, F1 for consensus misses, and consensus-aligned retention of $.1807$, $.2661$, and $.9435$; Bayesian-CJ obtains $.0688$, $.1190$, and $.9815$, and Cluster-BT obtains $.2715$, $.3523$, and $.9052$. Retention is specificity on consensus-aligned decisive choices. Nonzero Bayesian-CJ recall cannot arise solely from changing the evaluation slice if its evaluated predictions equal the defining consensus direction. Reference direction, decision rule, and analysis version must be verified before comparing with main Table~3.

\paragraph{Partition-stability diagnostic.}
A three-way arm analysis preserves \odysse{}'s lowest rater-macro NLL point estimate for
$K=2,3,4$, but assignment stability is weak (ARI near zero; NMI at most $.067$). This
supports predictive transfer under training-defined partitions rather than persistent human
latent-group identity.

\paragraph{Response-process diagnostic.}
The response-process diagnostic gives Tie NLL $.2881$ for the population model and $.2378$ for
the participant-specific model (gain $+.0504$, 95\% CI $[.0336,.0694]$).
Response-matched decisive-choice NLL is $.5448$ for the shared model and $.5373$ for
\odysse{} (gain $+.0074$, $[.0019,.0134]$).

\paragraph{Consensus-miss recovery.}
In main Table~3, the high-opposition cohort is selected from training responses. A consensus miss is a held-out decisive choice opposite the training-fold Bayesian-CJ consensus direction; consensus-miss recall is the fraction of these choices correctly predicted. \odysse{} attains $.165$ (95\% CI $[.128,.213]$) versus $.082$ ($[.058,.108]$) for Cluster-BT. Their reported held-out accuracies are $.736$ and $.732$, respectively (Bayesian-CJ: $.719$). Held-out accuracy measures the fraction of decisive held-out choices correctly predicted. The reported Bayesian-CJ consensus-miss recall is zero within the cohort, which is necessary only if the evaluated predictor equals the defining direction. The two diagnostics' reference and prediction rules and the accuracy aggregation scope require verification. Values are retained as reported rather than recomputed.

\section{Reproducibility Notes}
\label{sec:supp-reproducibility}

Controlled simulations use seeds 100--109, while the paired component
and position audits use seeds 100--102. Controlled-study confidence
intervals resample datasets and then paired seeds within dataset.
Human-study confidence intervals use 5,000 paired participant-bootstrap
replicates with random seed 20260820, retaining each sampled
participant's predictions from all methods and repeated splits.

Table~\ref{tab:data-flow} summarizes the controlled-study data
partitions. Model-specific optimization settings and candidate grids are
reported alongside their definitions in Section~\ref{sec:supp-method};
data-generating and inference settings are reported in
Section~\ref{sec:supp-controlled}.

\bibliography{references}